\documentclass[conference]{IEEEtran}
\IEEEoverridecommandlockouts

\usepackage{cite}
\usepackage{amsmath,amssymb,amsfonts}
\usepackage{algorithmic}
\usepackage{graphicx}
\graphicspath{{figures/}}
\usepackage{textcomp}
\usepackage{xcolor}
\usepackage{url}
\usepackage{booktabs}
\usepackage{tikz}
\usetikzlibrary{shapes.geometric,arrows.meta,positioning,fit,backgrounds}
\usepackage{stfloats}

\def\BibTeX{{\rm B\kern-.05em{\sc i\kern-.025em b}\kern-.08em
    T\kern-.1667em\lower.7ex\hbox{E}\kern-.125emX}}

\newcommand{\nuscEncoder}{0.437}
\newcommand{\nuscFused}{0.523}
\newcommand{\nuscVisionOracle}{1.964}

\newcommand{\nuscFusedGain}{3.8$\times$}
\newcommand{\nuscRpeVision}{5.222}
\newcommand{\nuscRpeEncoder}{0.080}
\newcommand{\nuscRpeFused}{0.181}
\newcommand{\nuscRpeRotFused}{0.699}
\newcommand{\nuscRpeRotEncoder}{0.651}

\newcommand{\trackVisionNusc}{1.40}
\newcommand{\trackFusedNusc}{1.81}

\newcommand{\rateFusedNusc}{551}

\newcommand{\adiAmrStereoMean}{0.242}
\newcommand{\adiAmrFusedDiffMean}{0.097}
\newcommand{\adiAmrWheelOnlyMean}{0.105}

\newcommand{\degBlackoutVision}{N/A}

\newcommand{\degBlackoutFused}{0.132}
\newcommand{\degBlackoutEncoder}{0.105}

\newcommand{\degSlipVision}{0.249}
\newcommand{\degSlipFused}{0.287}
\newcommand{\degSlipEncoder}{1.106}

\providecommand{\nuscEncoder}{??}
\providecommand{\nuscFused}{??}
\providecommand{\nuscVisionOracle}{??}

\providecommand{\nuscFusedGain}{??}
\providecommand{\trackVisionNusc}{??}
\providecommand{\trackFusedNusc}{??}

\providecommand{\rateFusedNusc}{??}

\providecommand{\adiAmrStereoMean}{??}
\providecommand{\adiAmrFusedDiffMean}{??}
\providecommand{\adiAmrWheelOnlyMean}{??}

\providecommand{\degBlackoutVision}{??}
\providecommand{\degBlackoutFused}{??}
\providecommand{\degBlackoutEncoder}{??}

\providecommand{\degSlipVision}{??}
\providecommand{\degSlipFused}{??}
\providecommand{\degSlipEncoder}{??}

\begin{document}

\title{\fontsize{24pt}{24pt}\selectfont Toward Industrial-Grade Visual Odometry: Tightly\\ Coupled Encoder Fusion in cuVSLAM}

\author{ \IEEEauthorblockN{ Dara Molloy\IEEEauthorrefmark{1}, Wonju Lee\IEEEauthorrefmark{1}, David Adley\IEEEauthorrefmark{1}, Petar Trslic\IEEEauthorrefmark{1}, Onias Castelo\IEEEauthorrefmark{1}\\ Conor Ferguson\IEEEauthorrefmark{1}, Hesam Rabeti\IEEEauthorrefmark{2} } \IEEEauthorblockA{ \IEEEauthorrefmark{1}\textit{Analog Devices} \qquad \IEEEauthorrefmark{2}\textit{NVIDIA}\\ Dara.Molloy@analog.com } }

\maketitle

\begin{abstract}
Visual odometry provides accurate motion estimates and constrains drift by tracking
persistent scene landmarks, but can fail under low texture or visual corruption and lacks
direct metric scale in monocular configurations. Wheel encoders provide complementary metric
motion constraints that are insensitive to scene appearance and lighting, yet they
accumulate drift and are vulnerable to slip. This paper integrates wheel-encoder odometry into cuVSLAM as a tightly
coupled factor in both the pose solver and bundle-adjustment backend, with support for
differential-drive and Ackermann kinematics. On the 13-segment ADI-AMR stereo
benchmark, fusion improves the stereo vision-only baseline from
\adiAmrStereoMean\,m to \adiAmrFusedDiffMean\,m mean absolute pose error. On the
nuScenes mini set,
fusion reduces mean absolute pose error from \nuscVisionOracle\,m to \nuscFused\,m against a
scale-corrected monocular baseline, a factor of \nuscFusedGain, and recovers metric scale
directly rather than through an oracle alignment. The added constraint
preserves real-time tracking, with per-frame runtime remaining below 2\,ms. Controlled degradation experiments show that fusion remains
bounded during camera blackout by falling back to encoder constraints, while under wheel
slip a deviation gate down-weights the corrupted encoder residual, keeping fusion close to
vision-only accuracy rather than degrading to the encoder-only failure mode. These results show that tightly coupled
encoder factors improve metric robustness without sacrificing visual-odometry efficiency.
\end{abstract}


\section{Introduction}
\label{sec:intro}

Visual odometry and visual SLAM systems serve as the primary localization backbone for wheeled ground robots, combining low cost, small form factor, and high-rate motion information. CUDA-accelerated implementations such as cuVSLAM~\cite{korovko_cuvslam_2025} enable real-time multi-camera visual estimation on edge devices with minimal latency, essential for mobile robots deployed on resource-constrained platforms. However, purely visual estimation exhibits fundamental failure modes on ground vehicles in real-world industrial and indoor settings.

A monocular camera cannot recover metric scale from bearing measurements alone~\cite{wu_vins_2017,kang_vins-vehicle_2019}. Stereo systems recover metric scale but suffer from poor triangulation accuracy on distant structure, a critical limitation in large indoor warehouses and outdoor logistics environments. Textureless corridors, motion blur from rotation-heavy maneuvers, dynamic occlusion, and lighting variations starve the visual frontend of reliable features, causing tracking dropouts precisely in the warehouses, manufacturing plants, and indoor environments where wheeled robots are most commonly deployed~\cite{luo_w-vslam_2024,filip_lidar_2023}. Recent industrial deployments document this challenge explicitly, with encoder-only dead reckoning outperforming cuVSLAM on rotation-heavy segments where motion blur degrades tracking~\cite{abihana_industrial_2026}.

Repetitive industrial structure, including warehouse racking and storage shelving, systematically defeats visual feature matching. Wheel encoders provide high-rate metric constraints independent of scene appearance and remain available during visual degradation, making stereo-encoder platforms well suited to industrial AMRs.

Loosely coupled fusion retains separate visual and encoder states, then reconciles their pose estimates in a subsequent filter or backend. Tightly coupling the encoder channel into the same pose-estimation and bundle-adjustment operations that solve for visual geometry preserves the low-latency frontend required on edge hardware and eliminates state redundancy, reducing overhead and improving responsiveness for real-time control on mobile platforms. Real robotic fleets remain heterogeneous, requiring support for both differential-drive AMRs and Ackermann-steered vehicles within a single codebase; a kinematic-agnostic integration scheme avoids hard-coded drivetrain assumptions.

This work integrates wheel encoder odometry into cuVSLAM as a tightly coupled factor in the pose solver and bundle-adjustment backend. Specific contributions include:
\begin{itemize}
  \item a kinematic-model-agnostic preintegration scheme based on SE(2) piecewise-arc integration and a motion-scaled information model that unifies differential-drive and Ackermann kinematics
  \item a soft encoder-constrained pose solver that adds a weighted residual to the existing robust optimization rather than introducing a second estimator
  \item a state machine and sliding-window backend that stay robust to visual starvation via encoder fallback and to wheel slip via a deviation gate
\end{itemize}
The paper evaluates fusion across two kinematic families: the ADI-AMR platform with differential-drive kinematics (13 maneuver segments) and nuScenes automotive data with Ackermann kinematics (9 scenes). Induced degradation via camera blackout and wheel slip injection provides quantitative evidence of fusion robustness under single-channel failure modes, demonstrating that fusion is the only configuration that remains bounded when either sensor stream fails.


\section{Related Work}
\label{sec:related-work}

\paragraph{Wheel-Encoder Odometry and Kinematic Models}
Wheel encoders provide metrically scaled, low-latency motion measurements on ground vehicles. The classical odometry motion model of Thrun et al.~\cite{thrun_probabilistic_2005} grows positional and angular uncertainty with distance and rotation traveled. Encoder accuracy depends on intrinsic calibration because wheel radius, baseline, track width, and tire pressure affect reported displacement. Kok Seng Chong and Kleeman~\cite{kok_seng_chong_accurate_1997} characterize encoder error sources and calibrate differential-drive odometry, while K\"ummerle et al.~\cite{kummerle_simultaneous_2012} jointly estimate wheel parameters and sensor extrinsics during SLAM. Learning-based and preintegrated methods instead model residual error explicitly: Brossard et al.~\cite{brossard_learning_2019} learn wheel and IMU error corrections, Fazekas and G\'asp\'ar~\cite{fazekas_wheel_2024} weight calibration measurements by predicted error likelihood, and Potokar et al.~\cite{potokar_robust_2024} jointly estimate slip and geometry from wheel preintegration. These methods improve the wheel channel itself; this work instead uses calibrated wheel odometry as a complementary constraint within a visual estimator and addresses transient failure of either sensing channel.

\paragraph{Visual-Inertial and Visual-Wheel Fusion}
Visual-inertial-wheel systems incorporate encoder constraints into an inertial state estimator. Zuo et al.~\cite{zuo_visual-inertial_2022} impose skid-steer kinematic constraints in a sliding-window VIO estimator; Hua et al.~\cite{hua_piekf-viwo_2023} use a partial invariant EKF; and Zhang et al.~\cite{zhang_pl-viwo_2025,zhang_pl-viwo2_2025} combine point-line visual features with inertial-wheel odometry. Wei~\cite{wei_positioning_2025} tightly couples wheel odometry and VIO for off-road navigation, while Niu et al.~\cite{niu_accurate_2020} use encoder measurements to initialize metric scale. Quan et al.~\cite{quan_tightly-coupled_2019} tightly couple monocular visual odometry, wheel encoders, and a MEMS gyroscope. These methods establish the value of wheel factors for ground-vehicle estimation, but all introduce inertial sensing. In contrast, this work integrates encoder odometry directly into cuVSLAM's visual pose solve and sliding-window backend without an inertial state, and evaluates the same residual construction on differential-drive and Ackermann platforms.

\paragraph{LiDAR-Wheel Fusion}
LiDAR-based systems demonstrate complementary approaches to integrating wheel constraints. Junior et al.~\cite{junior_ekf-loam_2022} couple LiDAR and wheel odometry through an EKF for confined, feature-sparse spaces, while Guadagnino et al.~\cite{guadagnino_kinematic-icp_2025} introduce wheel-kinematic constraints into point-cloud alignment. Yuan et al.~\cite{yuan_liwo_2023} tightly couple LiDAR, inertial, and wheel measurements in bundle adjustment, and Gong et al.~\cite{gong_rss-liwom_2023} use an iterated Kalman filter with LiDAR, IMU, wheel, and motor encoders. Okawara et al.~\cite{okawara_tightly-coupled_2025} tightly couple LiDAR, IMU, and wheel odometry in a factor graph and learn an online neural kinematic model for a skid-steering robot. Their work demonstrates tight wheel integration in a multi-sensor factor graph; this work targets a visual-only cuVSLAM estimator, shares the wheel residual between its latency-critical frontend and bundle-adjustment backend, and supports two wheel kinematic families. Controlled camera-blackout and wheel-slip experiments further isolate the complementary failure modes that the fusion architecture must handle.

\section{System Architecture and Encoder Integration}
\label{sec:encoder-integration}

\subsection{System Architecture}
\label{sec:overview}

cuVSLAM~\cite{korovko_cuvslam_2025} is a CUDA-accelerated visual SLAM system that separates pose estimation into a low-latency frontend and an asynchronous backend for map refinement. The frontend ingests stereo or multi-camera image streams, performs feature detection and tracking across frames, maintains a local odometry map of recent keyframe poses and their observed landmarks, and solves per-frame pose via robust perspective-n-point (PnP) optimization~\cite{lepetit_epnp_2009}. Key observations are refined in a sliding-window bundle adjustment~\cite{triggs_bundle_2000} that runs on the GPU, leveraging the parallelism of landmark and pose updates. The backend builds a globally consistent map through pose-graph optimization and loop-closure detection, decoupled from the frontend's real-time loop.

Encoder odometry integrates into both frontend and backend without altering this separation. Between consecutive frames, encoder measurements (tick counts or speed and steering angle) are accumulated and preintegrated into a delta pose, relative odometry in the robot frame. On the frontend, this delta enters the per-frame pose solve as an additional weighted residual term, competing alongside the reprojection residuals from matched features, forming the soft-encoder-constrained PnP; on the backend, per-keyframe deltas contribute analogous factors to the windowed bundle adjustment. A state machine arbitrates between joint fusion and encoder-only fallback at each frame, allowing the system to degrade gracefully to dead reckoning during camera blackout rather than losing the pose estimate outright. The residual formulation, backend factors, and state machine are detailed in the following subsections.

\begin{figure*}[t]
\centering
\resizebox{0.9\textwidth}{!}{%
\begin{tikzpicture}[
	font=\scriptsize,
	node distance=6mm and 6mm,
	block/.style={draw, rounded corners, minimum height=7mm, minimum width=20mm, align=center, fill=blue!6},
	wblock/.style={draw, rounded corners, minimum height=7mm, minimum width=20mm, align=center, fill=orange!12},
	sblock/.style={draw, rounded corners, minimum height=7mm, minimum width=20mm, align=center, fill=green!10},
	input/.style={draw, ellipse, minimum height=6mm, minimum width=16mm, align=center, fill=gray!10},
	arr/.style={-Latex, thick}
]
	\node[input] (cam) {Cameras};
	\node[input, below=of cam] (wheel) {Encoders};

	\node[block, right=of cam] (2d) {2D frontend\\(features, tracking,\\keyframe selection)};
	\node[wblock, right=of wheel] (preint) {Encoder\\preintegration};

	\node[sblock, below right=4mm and 6mm of 2d, xshift=2mm] (sm) {Encoder-tracking\\state machine};

	\node[block, above right=4mm and 8mm of sm] (softpnp) {3D frontend:\\SoftEncoderPnP\\(Eq.~\ref{eq:softencoderpnp})};

	\node[block, right=14mm of softpnp] (map) {Local odometry map\\(keyframes + landmarks)};

	\node[block, below=10mm of map] (backend) {Backend: windowed BA\\(reprojection + encoder\\+ flat-ground factors)};

	\draw[arr] (cam) -- (2d);
	\draw[arr] (wheel) -- (preint);
	\draw[arr] (2d) -- (softpnp);
	\draw[arr] (preint) -- (softpnp);
	\draw[arr] (preint) |- (backend.west);
	\draw[arr] (sm) -- (softpnp);
	\draw[arr] (softpnp) -- (map);
	\draw[arr] (map) -- (backend);
	\draw[arr] (backend) -- (map);
\end{tikzpicture}}
\caption{cuVSLAM with encoder odometry attached at both levels: per-frame
preintegration feeds SoftEncoderPnP under the arbitration of the state machine,
and per-keyframe preintegration adds factors to the backend bundle adjustment.}
\label{fig:system-overview}
\end{figure*}
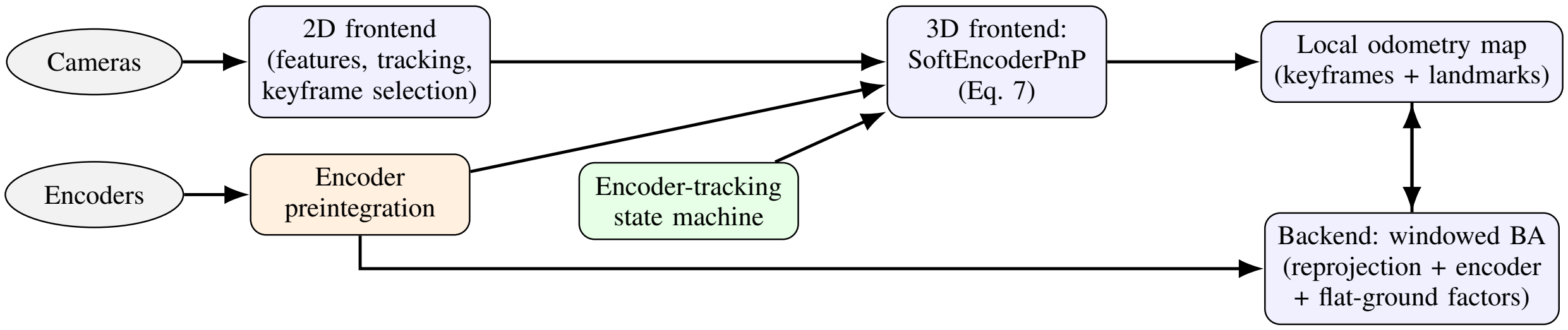

\subsection{Kinematic Model}
\label{sec:kinematic-model}

\paragraph{Per-platform kinematics} This work integrates wheel encoder odometry through two kinematic families, mapped to the evaluated platforms: differential drive on ADI-AMR and the Ackermann model for the nuScenes vehicle. Both compute an incremental arc length $ds$ and heading change $d\theta$ from raw encoder readings. A rotary quadrature encoder's tick count $\Delta u$ yields rotation $\Delta\phi = 2\pi\,\Delta u / T$ for ticks-per-revolution $T$.

For differential drive (ADI-AMR), given left and right tick counts $\Delta u_l, \Delta u_r$, wheel radius $r$, track width $b$, and $T$, the per-side arc lengths are $d_{l,r} = 2\pi\,\Delta u_{l,r} r / T$, giving
\begin{equation}
ds = \tfrac{1}{2}(d_l + d_r), \qquad d\theta = (d_r - d_l)/b .
\end{equation}
For the Ackermann-steered platform (nuScenes), given speed $v$, steering angle $\phi$, wheelbase $L$, and interval $dt$, the Ackermann model gives
\begin{equation}
ds = v\, dt, \qquad d\theta = \frac{v}{L}\tan(\phi)\, dt .
\end{equation}
Both follow standard mobile-robot kinematics~\cite{siegwart_introduction_2011} and share idealizing assumptions: pure rolling without slip, rigid geometry, planar motion, and time synchronization with vision. Model violations manifest as inconsistency against visual constraints. Section~\ref{sec:state-machine} handles this inconsistency through the motion-scaled uncertainty model and the fallback mechanism.

\paragraph{Shared SE(2) integrator} Both kinematic models feed $(ds, d\theta)$ increments into a piecewise SE(2) integrator. For small headings ($|d\theta| < 10^{-4}$), the step is treated as straight motion; otherwise, the closed-form circular-arc increment applies:
\begin{equation}
\rho = \frac{ds}{d\theta}, \quad
dx_{\text{b}} = \rho \sin(d\theta), \quad
dy_{\text{b}} = \rho\,(1-\cos(d\theta)),
\end{equation}
matching the $\mathrm{Pose2}$ exponential-map form used in factor-graph libraries. Heading is maintained as a scalar updated by addition rather than as a rotation matrix, avoiding orthonormality drift. Both kinematic models share this integrator and an identical motion-scaled information matrix, so the fusion residual and state machine remain model agnostic: a new drivetrain requires only its kinematic model, while the integration and uncertainty schemes are reused unchanged.

\paragraph{Motion-scaled uncertainty} Residual weighting relies on uncertainty estimates that inflate covariance proportionally to motion magnitude, absorbing slip and systematic errors~\cite{thrun_probabilistic_2005,okawara_tightly-coupled_2025}. The formulation depends only on accumulated arc length and rotation:
\begin{align}
\sigma_x &= \max(\alpha_x s, \epsilon_x), \quad
\sigma_y = \max(\alpha_y s, \epsilon_y), \\
\sigma_\theta &= \max(\alpha_\theta \Theta, \epsilon_\theta),\\
\Omega_{\text{planar}} &= \mathrm{diag}(\sigma_x^{-2}, \sigma_y^{-2}, \sigma_\theta^{-2}),
\end{align}
where $s$ and $\Theta$ are the total arc length and rotation accumulated over the window, not the net displacement between its endpoints. Accumulating the traveled distance rather than the net displacement means uncertainty grows monotonically with motion even when the vehicle backtracks and its net displacement stays near zero. This diagonal approximation absorbs heading-to-lateral coupling by inflating $\alpha_y$ relative to $\alpha_x$, which is adequate for inter-frame windows; the full $3\times3$ covariance remains a drop-in refinement for the backend. Parameters are calibrated per platform for statistically consistent normalized residuals and stored in calibration.

\subsection{Observability and Degeneracy}
\label{sec:observability}

Encoder odometry is purely relative; vision supplies complementary, drift-bounded constraints. Height, roll, and pitch are unobservable under the planar-motion assumption and are constrained by flat-ground priors. Lateral motion is unobservable by the differential-drive and Ackermann models, so wheel-vision inconsistency triggers the state-machine arbitration in Section~\ref{sec:state-machine}.

\subsection{Visual-Encoder Fusion}
\label{sec:fusion}

\paragraph{Per-frame fusion} The delta preintegrated since the previous frame is transformed into the rig frame and passed, together with the current frame's 2D--3D correspondences, into a joint 6-DOF Levenberg--Marquardt pose solve. This soft-encoder-constrained PnP generalizes robust PnP with a motion prior. The six-dimensional residual concatenates the planar encoder prediction and the flat-ground prior:
\begin{equation}
\label{eq:softencoderpnp}
J(\mathbf{T}) = \underbrace{\sum_i \rho_{\text{H}}\!\big(r_i^\top \Omega_i r_i\big)}_{\text{reprojection}}
\;+\; \underbrace{r_{\text{m}}^\top \Omega_{\text{m}}\, r_{\text{m}}}_{\text{encoder prior}},
\qquad r_{\text{m}} = \begin{bmatrix} r_{\text{e}} \\ r_{\text{fg}} \end{bmatrix},
\end{equation}
where $r_{\text{e}}$ is a three-vector planar residual comparing the pose-implied relative motion $[\Delta x, \Delta y, \Delta\theta]$ against the prediction, and $r_{\text{fg}}$ is a flat-ground residual on roll, pitch, and height. $\Omega_{\text{m}}$ is block-diagonal, with $\Omega_{\text{planar}}$ in the upper $3\times 3$ block and a fixed, high flat-ground information $\Omega_{\text{fg}}$ in the lower block. The constraint is soft: it contributes one weighted residual term that competes with the visual terms inside the same optimization, rather than reducing pose degrees of freedom. The reprojection term uses the Huber loss $\rho_{\text{H}}$~\cite{huber_robust_1964}. The Jacobian is derived with respect to a right SE(3) perturbation, following the on-manifold inertial preintegration convention~\cite{forster_manifold_2017}.

\paragraph{Backend fusion} At keyframe boundaries, the per-keyframe delta contributes factors to the sliding-window bundle adjustment: an encoder factor linking consecutive poses through the planar residual $r_{\text{e}}$, and a separate flat-ground prior factor per pose. The backend keeps these as two distinct factor families, sharing the preintegrated $(ds, d\theta)$ inputs and $\Omega_{\text{planar}}$ weighting with the per-frame solve. All factor families are combined in a single Levenberg--Marquardt solve using Schur-complement reduction~\cite{triggs_bundle_2000}, adding residual blocks to the existing bundle adjustment.

\paragraph{Single-camera rigs} For the same monocular camera configuration, structure is recovered only up to an unknown, drifting scale. A dedicated monocular backend tracks arbitrary-scale landmarks and takes its metric scale from the encoders, via the ratio of encoder-predicted to monocular-solver displacement. Because this scale is inherited directly from the wheel kinematic model, any error in calibrated wheel radius propagates linearly into every scaled landmark and pose. Once scaled, the monocular landmarks are handed to the same joint fusion pipeline used for stereo, without further modification.

\subsection{State Machine Integration}
\label{sec:state-machine}

Fusion is arbitrated by a dedicated state machine alongside cuVSLAM's visual tracker. The system bootstraps in vision-only mode, since encoder odometry supplies only planar pose deltas and no landmark structure, so the initial 3D map must be triangulated from vision before any frame can localize against it. In steady state, the frontend chooses per frame between three behaviors:
\begin{itemize}
\item \textbf{Joint fusion} (the default) when enough matched observations are available.
\item \textbf{Encoder-only fallback} when visual observations or inlier count fall below the configured minimum threshold, but an encoder prediction is available to fall back on.
\item \textbf{Tracking loss}, only when visual observations are similarly insufficient and no encoder prediction is available either, leaving neither channel to localize against.
\end{itemize}

When observation or inlier count falls below threshold, the state machine switches to encoder-only fallback. It propagates the rig pose from preintegrated $(\Delta x, \Delta y, \Delta\theta)$, flat-ground priors, and $\Omega_{\text{planar}}$, maintaining the pose stream and keyframe production until visual observations restore joint fusion. This fallback remains operational through camera blackout, where vision-only tracking aborts.

Wheel slip corrupts the encoder channel while vision remains intact, so it requires a separate deviation gate. Comparing wheel-claimed motion with the fused estimate would be tautological because the latter is seeded from the wheel prediction. Instead, each fused frame runs a second, vision-only PnP solve with no wheel prior; the wheel residual $r_{\text{e}}$ is evaluated against this independent reference once per frame and held fixed for the solve.

The residual is normalized by claimed motion and smoothed by exponential moving averages of current disagreement and its adaptive baseline. The baseline decays rapidly and rises slowly, preventing a slip event from raising its own threshold. Their ratio drives a truncated-least-squares deadband that retains full encoder trust near the baseline and suppresses it when disagreement is large. The resulting scalar down-weights only the translational block of $\Omega_{\text{planar}}$ (Eq.~\ref{eq:softencoderpnp}); the flat-ground and rotational terms remain active. The observation-count threshold governs visual fallback, while the deadband governs wheel distrust. Keyframing follows either the visual criterion or a distance threshold, so extended fallback does not starve the bundle-adjustment window.

\section{Experimental Setup}
\label{sec:setup}

We evaluate four odometry configurations for metric-scale trajectory accuracy, robustness to sensor degradation, and computational cost.

\subsection{Platforms and Datasets}
\label{sec:platform}

\subsubsection{Analog Devices Automated Mobile Robot}
\label{sec:adiamr}

\begin{figure}[t]
\centering
\includegraphics[width=0.8\columnwidth]{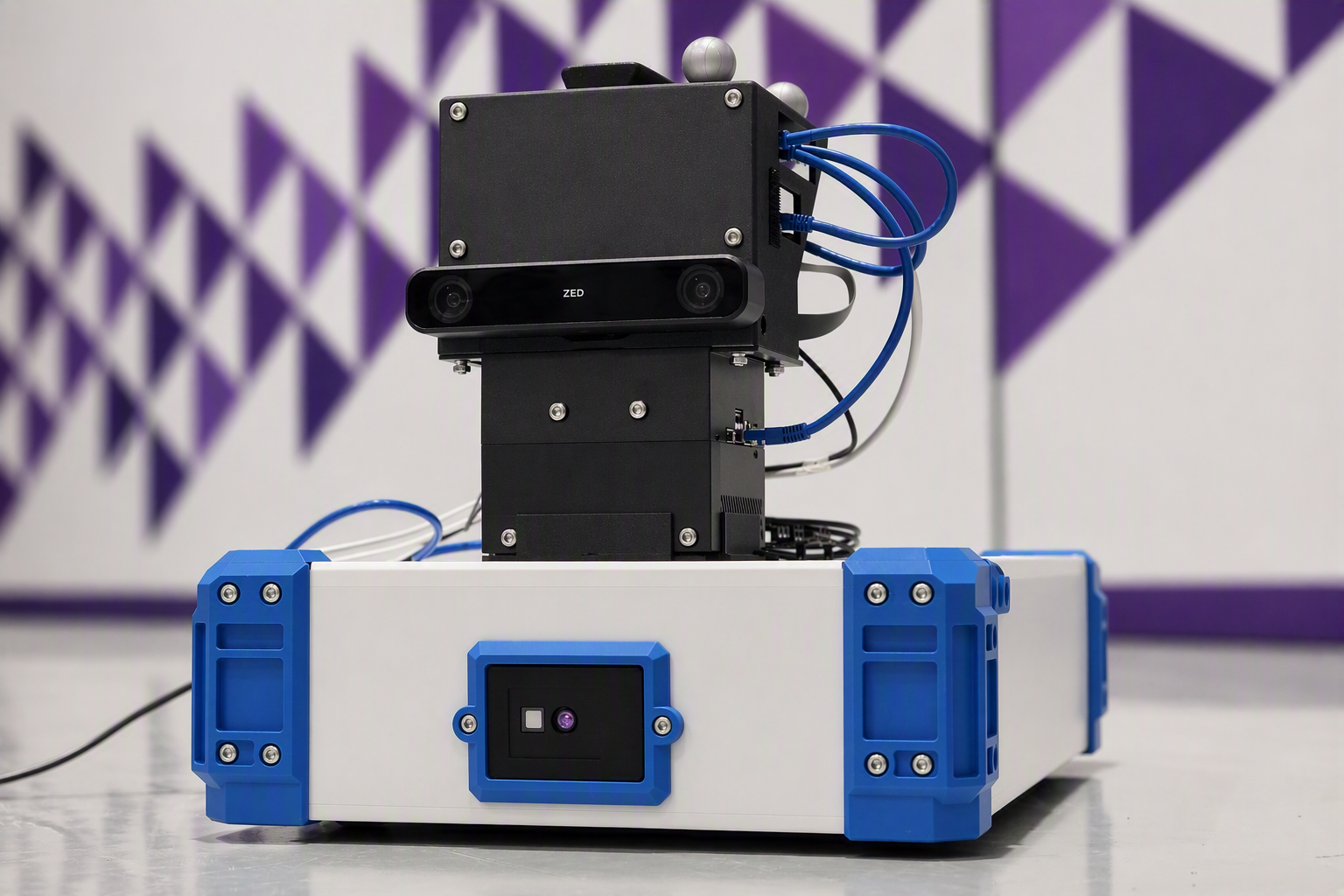}
\caption{The ADI-AMR industrial mobile robot platform used for data collection.}
\label{fig:adi-amr}
\end{figure}

\usetikzlibrary{calc}
\begin{figure*}[t]
\centering
\resizebox{0.95\textwidth}{!}{%
\begin{tikzpicture}[
  font=\scriptsize,
  node distance=7mm and 13mm,
  block/.style={draw, rounded corners, minimum height=8mm, minimum width=23mm, align=center, fill=blue!6},
  mcu/.style={draw, rounded corners, minimum height=8mm, minimum width=23mm, align=center, fill=orange!12},
  sensor/.style={draw, ellipse, minimum height=7mm, minimum width=20mm, align=center, fill=gray!12},
  trig/.style={-Latex, thick, red!70!black, dashed},
  data/.style={-Latex, thick},
]
  \node[sensor] (vicon) {Vicon};
  \node[mcu, right=18mm of vicon] (esp) {ESP32\\master clock\\2100\,Hz fan-out};
  \node[block, above right=5mm and 15mm of esp] (imu) {IMU (ADIS16507)\\2100\,Hz};
  \node[block, right=15mm of esp] (zed) {ZED X Wide\\30\,Hz ($\div 70$)};
  \node[mcu, below right=5mm and 15mm of esp] (stm) {STM32\\encoder counters\\210\,Hz ($\div 10$)};
  \node[sensor, below=8mm of stm] (enc) {Wheel encoders $\times 2$\\(TMCS-40, quadrature)};
  \node[block, right=14mm of zed] (gmsl) {GMSL2 Quad-Link\\capture board};
  \node[block, right=16mm of gmsl] (jetson) {Jetson Orin AGX\\(synchronized\\recording / cuVSLAM)};
  \draw[trig] (vicon) -- node[above]{Master Trigger} (esp);
  \draw[trig] (esp) -- node[sloped,above]{trigger} (imu);
  \draw[trig] (esp) -- node[above]{trigger} (zed);
  \draw[trig] (esp) -- node[sloped,above]{trigger} (stm);
  \draw[data] (enc) -- node[right]{hw timer} (stm);
  \draw[data] (zed) -- (gmsl);
  \draw[data] (gmsl) -- (jetson);
  \draw[data] (imu.east) -| ($(jetson.north)+(0,6mm)$) -- (jetson.north);
  \draw[data] (stm.east) -| ($(jetson.south west)!0.33!(jetson.south east)$);
  \coordinate (gtlow) at ($(enc.south)+(0,-8mm)$);
  \coordinate (gtend) at ($(jetson.south west)!0.67!(jetson.south east)$);
  \draw[data] (vicon.south) |- (gtlow) -| (gtend);
  \node[below] at ($(vicon.south |- gtlow)!0.5!(gtend |- gtlow)$) {ground truth};
  \node[below=11mm of esp, anchor=north west, xshift=-22mm] (leg) {};
  \draw[trig] ($(leg)+(0,0)$) -- ++(8mm,0) node[right, black]{hardware trigger};
  \draw[data] ($(leg)+(0,-4mm)$) -- ++(8mm,0) node[right]{sensor data};
\end{tikzpicture}}
\caption{Hardware-synchronized acquisition platform for the ADI-AMR dataset. A Vicon-derived 2100\,Hz master trigger is fanned out by an ESP32 to the stereo camera (every 70th pulse, 30\,Hz), the STM32 encoder counters (every 10th pulse, 210\,Hz), and the IMU (every pulse, 2100\,Hz); an NVIDIA Jetson Orin AGX records all streams. Dashed arrows denote hardware triggers, solid arrows sensor data. The IMU is present but unused in this work.}
\label{fig:hw-platform}
\end{figure*}
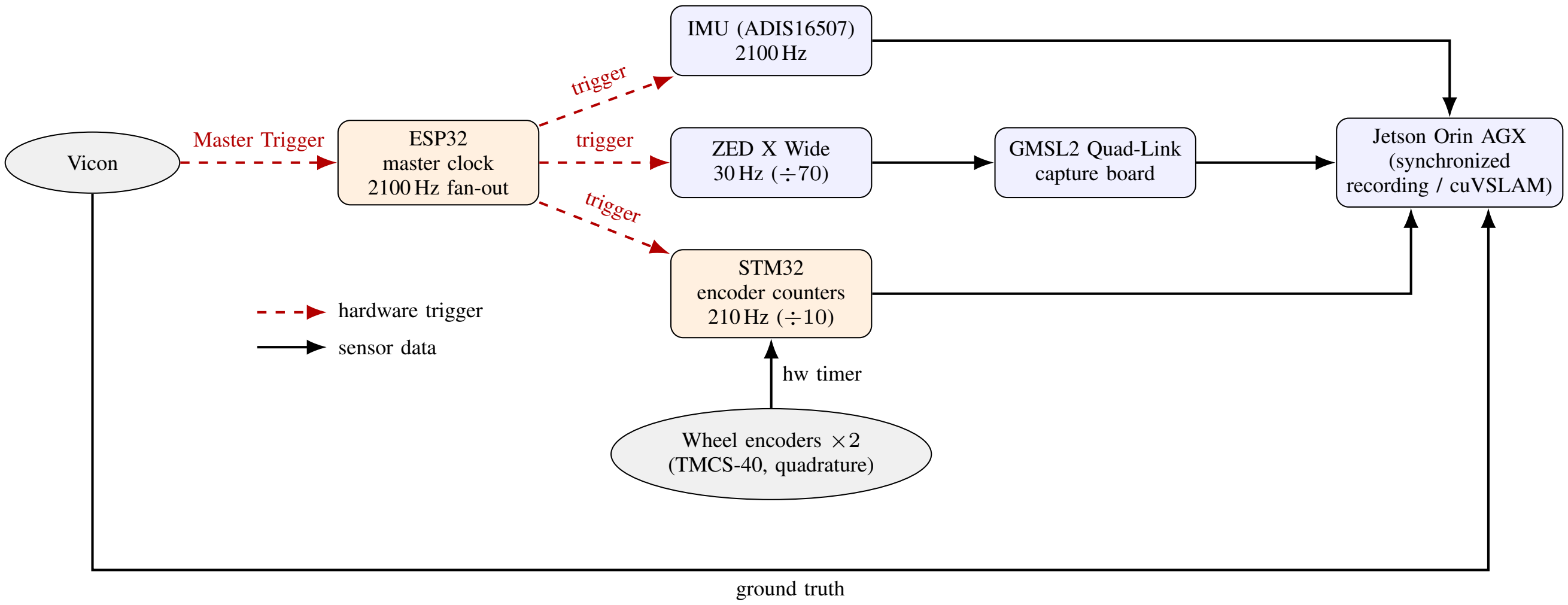

ADI-AMR is a differential-drive industrial automated mobile robot with wheel radius approximately 5 cm and wheelbase approximately 29 cm. It carries a ZED-X stereo camera and a pair of high-resolution Analog Devices optical encoders (TMCS-40), sampled at 210\,Hz and quantizing wheel rotation at 40{,}000 ticks per revolution, rendering quantization error negligible relative to the wheel-slip and calibration errors studied in this work. Ground truth is obtained from a Vicon marker mounted on the robot. The dataset comprises 13 segments spanning circular paths, in-place rotations, square patterns, point-to-point traversals, and mixed general maneuvering through an industrial floor, with individual segment durations ranging from 52\,s to 246\,s.

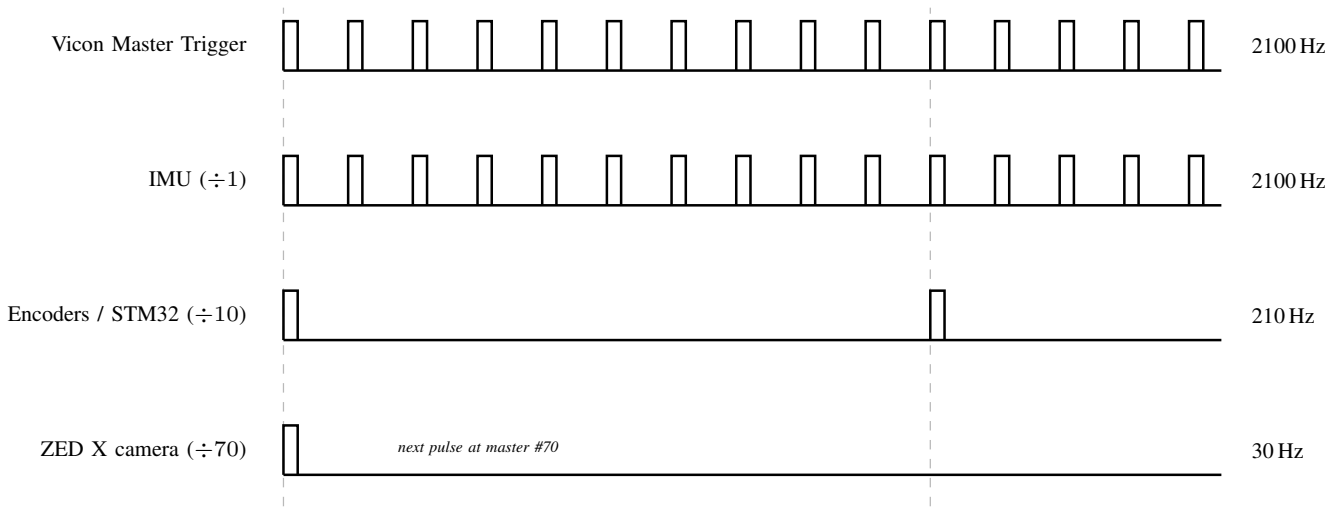
\begin{figure}[b]
\centering
\resizebox{\columnwidth}{!}{%
\begin{tikzpicture}[
  x=0.72cm, y=1cm,
  font=\scriptsize,
  pulse/.style={thick},
  guide/.style={gray!55, dashed},
]
  \def\ph{0.55}
  \def\pw{0.22}
  \def\xmax{14}
  \def\ymaster{6}
  \def\yimu{4.5}
  \def\yenc{3}
  \def\ycam{1.5}
  \foreach \g in {0,10} {
    \draw[guide] (\g,\ycam-0.35) -- (\g,\ymaster+\ph+0.15);
  }
  \draw[pulse] (0,\ymaster) -- (\xmax+0.5,\ymaster);
  \foreach \i in {0,...,14} {
    \draw[pulse] (\i,\ymaster) -- (\i,\ymaster+\ph) -- (\i+\pw,\ymaster+\ph) -- (\i+\pw,\ymaster);
  }
  \draw[pulse] (0,\yimu) -- (\xmax+0.5,\yimu);
  \foreach \i in {0,...,14} {
    \draw[pulse] (\i,\yimu) -- (\i,\yimu+\ph) -- (\i+\pw,\yimu+\ph) -- (\i+\pw,\yimu);
  }
  \draw[pulse] (0,\yenc) -- (\xmax+0.5,\yenc);
  \foreach \i in {0,10} {
    \draw[pulse] (\i,\yenc) -- (\i,\yenc+\ph) -- (\i+\pw,\yenc+\ph) -- (\i+\pw,\yenc);
  }
  \draw[pulse] (0,\ycam) -- (\xmax+0.5,\ycam);
  \draw[pulse] (0,\ycam) -- (0,\ycam+\ph) -- (\pw,\ycam+\ph) -- (\pw,\ycam);
  \node[anchor=west, font=\tiny\itshape] at (1.6,\ycam+0.30) {next pulse at master \#70};
  \node[anchor=east] at (-0.4,\ymaster+\ph/2) {Vicon Master Trigger};
  \node[anchor=east] at (-0.4,\yimu+\ph/2) {IMU ($\div 1$)};
  \node[anchor=east] at (-0.4,\yenc+\ph/2) {Encoders / STM32 ($\div 10$)};
  \node[anchor=east] at (-0.4,\ycam+\ph/2) {ZED X camera ($\div 70$)};
  \node[anchor=west] at (\xmax+0.8,\ymaster+\ph/2) {2100\,Hz};
  \node[anchor=west] at (\xmax+0.8,\yimu+\ph/2) {2100\,Hz};
  \node[anchor=west] at (\xmax+0.8,\yenc+\ph/2) {210\,Hz};
  \node[anchor=west] at (\xmax+0.8,\ycam+\ph/2) {30\,Hz};
\end{tikzpicture}}
\caption{Pulse propagation on the synchronized platform. The 2100\,Hz master trigger drives the IMU on every pulse, the STM32 encoder counters on every tenth pulse (210\,Hz), and the camera on every seventieth pulse (30\,Hz). Dashed lines mark the shared phase at master pulses 0 and 10; the IMU lane is shown for completeness and is unused in this work.}
\label{fig:timing}
\end{figure}

All ADI-AMR sensor streams are hardware-synchronized to a common time base, so that camera frames, encoder counts, and ground-truth poses share a single clock and can be associated without software timestamp interpolation. As shown in Fig.~\ref{fig:hw-platform}, a Vicon lock signal serves as the master trigger and is conditioned into a 2100\,Hz pulse train that an ESP32 microcontroller distributes to every device. The stereo camera is exposed on every 70th pulse, yielding 30\,Hz frames; the wheel encoders are latched by an STM32 hardware counter on every 10th pulse, giving 210\,Hz odometry; and an on-board IMU, present but unused in this work, is triggered on every pulse at 2100\,Hz. Because the Vicon system doubles as the master clock, the motion-capture ground truth is inherently aligned with the sensor streams it scores. An NVIDIA Jetson Orin AGX ingests the camera over a GMSL2 quad-link capture board and the encoder counts over the STM32 link, and runs cuVSLAM on the recorded data. Fig.~\ref{fig:timing} shows the resulting pulse propagation across the master trigger and the three derived rates.

\subsubsection{nuScenes Dataset}
\label{sec:nuscenes}

nuScenes mini~\cite{caesar_nuscenes_2020} is included for its complementary sensing modality and kinematics: an Ackermann-steered passenger vehicle with wheel speed and steering angle available on the CAN bus, a forward-facing camera, and dataset-provided ego-pose ground truth. The CAN signal is sampled at 100\,Hz and coarsely quantized. The encoder resolution has been estimated at roughly 720 ticks per revolution equivalent, some 55$\times$ coarser than ADI-AMR's 40{,}000. Nine scenes are used, each approximately 20\,s in length.


\subsection{Estimator Configurations}
\label{sec:configurations}

Four configurations are evaluated. \textbf{Monocular} visual odometry, with the trajectory post-processed by rescaling to ground-truth scale via Sim(3) Umeyama alignment before scoring; this is an upper bound, not a deployable baseline for scale-dependent applications such as navigation, because a monocular camera cannot recover metric scale from bearing measurements alone. \textbf{Stereo} visual odometry in metric scale, using the stock cuVSLAM visual-only path with no wheel integration. \textbf{Encoder only} is pure dead-reckoning using wheel displacement (differential-drive on ADI-AMR; Ackermann kinematics on nuScenes) with no vision and no sensor fusion. \textbf{Vision + Encoder} is tightly coupled fusion, where wheel odometry is a preintegrated factor in the same pose-graph backend and bundle-adjustment solve.

\subsection{Metrics and Alignment}
\label{sec:metrics}

Trajectory accuracy is reported as absolute pose error (APE) translation RMSE in meters, computed with the \texttt{evo} trajectory-evaluation toolkit~\cite{sturm_benchmark_2012,grupp_evo_2017}. Stereo, Encoder only, and Vision + Encoder are evaluated after rigid $\mathrm{SE}(3)$ alignment, with no scale adjustment. Mono is evaluated after $\mathrm{Sim}(3)$ alignment because monocular vision does not provide metric scale.

\subsection{Induced-Degradation Protocol}
\label{sec:degradation-protocol}

To evaluate robustness under single-channel sensor loss, two degradations are injected into the exported dataset before any estimator runs:

\textbf{Camera blackout}: all camera frames whose timestamp falls in a 5-second window (5 s to 10 s after the first frame) are replaced with black images. This affects vision and vision+encoder; encoder-only is unaffected by construction.

\textbf{Wheel slip}: Wheel slip: brief traction-loss bursts arrive as a Poisson process (mean rate 0.3 Hz) and are scattered, non-overlapping, across the entire sequence, each lasting 0.1–1.0 s (drawn uniformly). Each burst scales the affected wheel's tick deltas by a randomly drawn factor, applied either above nominal (wheel spin) or below nominal (wheel skid). This affects encoder-only and vision+encoder; vision-only is unaffected by construction.
\section{Results}
\label{sec:results}

\subsection{Accuracy on ADI-AMR}
Table~\ref{tab:adi_amr_ape} reports per-segment translation APE across 13 ADI-AMR per-maneuver segments. On short, simple maneuvers (\emph{Circles}, \emph{InPlaceRot}, \emph{L-Shape}, \emph{SquareCCW/CW}), Stereo, Encoder only, and Vision + Encoder all track within a few centimeters of ground truth, and stereo-only is frequently the best of the three; the trajectory is too brief for either sensor's error mode to dominate. The gap opens on the two \emph{StressMixed} segments, which combine sustained fast motion, aggressive turns, and longer duration: Stereo APE reaches 1.923\,m and 0.361\,m as visual tracking degrades under motion blur and rapid viewpoint change, while Vision + Encoder stays bounded at 0.275\,m and 0.099\,m by drawing on the wheel odometry to carry the estimate through the difficult intervals. Averaged over all 13 segments, fusion improves mean stereo error by 2.5×, from \adiAmrStereoMean\,m to \adiAmrFusedDiffMean\,m. Notably, on StressMixed2 fusion (0.099\,m) outperforms both Stereo (0.361\,m) and Encoder only (0.127\,m) individually. Fusion is not the per-segment best in every case. On short, simple maneuvers where stereo already tracks at centimeter-level accuracy, such as SquareCCW1 (0.009\,m), the encoder provides little additional information and can introduce a small accuracy penalty. The value of fusion is therefore not per-segment optimality but tail-risk suppression: Stereo's worst-case APE reaches 1.923\,m on StressMixed1, whereas fusion's worst case is 0.275\,m. For deployment across a fleet, this reduction in severe errors is more important than winning every individual segment.

\begin{table}[t]
\centering
\caption{APE translation RMSE (meters) over 13 ADI-AMR per-maneuver segments. Lower is better. Best per row in bold.}
\label{tab:adi_amr_ape}
\begin{tabular*}{\columnwidth}{@{\extracolsep{\fill}}lccc@{}}
\toprule
\textbf{Segment} & \textbf{Stereo} & \textbf{Encoder} & \textbf{Stereo +} \\
 &  & \textbf{only} & \textbf{Encoder} \\
\midrule
Circles1 & 0.114 & \textbf{0.034} & 0.052 \\
InPlaceRot1 & 0.032 & \textbf{0.012} & 0.038 \\
L-Shape1 & 0.107 & 0.082 & \textbf{0.058} \\
OutAndBack1 & \textbf{0.100} & 0.223 & 0.186 \\
SquareCCW1 & \textbf{0.009} & 0.058 & 0.050 \\
SquareCW1 & \textbf{0.038} & 0.101 & 0.060 \\
StressMixed1 & 1.923 & \textbf{0.222} & 0.275 \\
Circles2 & 0.100 & \textbf{0.045} & 0.086 \\
L-Shape2 & 0.084 & 0.073 & \textbf{0.060} \\
OutAndBack2 & \textbf{0.114} & 0.162 & 0.158 \\
SquareCCW2 & 0.085 & 0.058 & \textbf{0.047} \\
SquareCW2 & \textbf{0.084} & 0.175 & 0.085 \\
StressMixed2 & 0.361 & 0.127 & \textbf{0.099} \\
\midrule
\textbf{Mean} & 0.242 & 0.105 & \textbf{0.097} \\
\bottomrule
\end{tabular*}

\end{table}

\begin{table}[b]
\centering
\caption{Per-scene APE (RMSE, m) on nuScenes mini split. Vision* is Sim(3)-aligned to ground-truth scale; Encoder only and Vision + Encoder are metrically scaled and scored under rigid alignment. Best per scene in bold.}
\label{tab:nuscenes}
\begin{tabular*}{\columnwidth}{@{\extracolsep{\fill}}lccc@{}}
\toprule
\textbf{Scene} & \textbf{Vision*} & \textbf{Encoder} & \textbf{Vision +} \\
 &  & \textbf{only} & \textbf{Encoder} \\
\midrule
0061 & 0.844 & \textbf{0.113} & 0.499 \\
0103 & 0.714 & \textbf{0.348} & 0.403 \\
0655 & 1.173 & \textbf{0.310} & 0.431 \\
0757 & 0.379 & \textbf{0.105} & 0.250 \\
0796 & 1.281 & \textbf{0.663} & 0.763 \\
0916 & 0.838 & 0.490 & \textbf{0.469} \\
1077 & 8.895 & 1.165 & \textbf{1.108} \\
1094 & 3.463 & \textbf{0.452} & 0.495 \\
1100 & \textbf{0.093} & 0.290 & 0.290 \\
\midrule
\textbf{Mean} & 1.964 & \textbf{0.437} & 0.523 \\
\bottomrule
\end{tabular*}

\end{table}

\subsection{Accuracy on nuScenes}
Table~\ref{tab:nuscenes} reports per-scene APE across nine nuScenes scenes. The encoder data transforms the monocular result: fusion reduces mean APE from \nuscVisionOracle\,m to \nuscFused\,m against the Sim(3)-aligned Mono baseline, a factor of \nuscFusedGain, and improves on Mono in eight of the nine scenes. The single scene where Mono leads, 1100, is one in which the vehicle is stationary for most of its duration, so the encoder has almost no signal to contribute.

Encoder-only dead reckoning is strong on this platform, at \nuscEncoder\,m, because the approximately 20\,s sequences accumulate little drift and the CAN speed signal provides accurate local translation. Monocular vision contributes no independent metric scale: its Sim(3) alignment is unavailable to the online fused estimator. In this short-horizon regime, visual reprojection can add more noise than correction, so fusion trails encoder-only. Scene 1077 is a counterexample, where fusion reaches 1.108\,m versus 1.165\,m for encoder-only, indicating that visual correction can help once accumulated motion error is sufficiently large.

\begin{figure}[b]
\centering
\includegraphics[width=0.95\columnwidth]{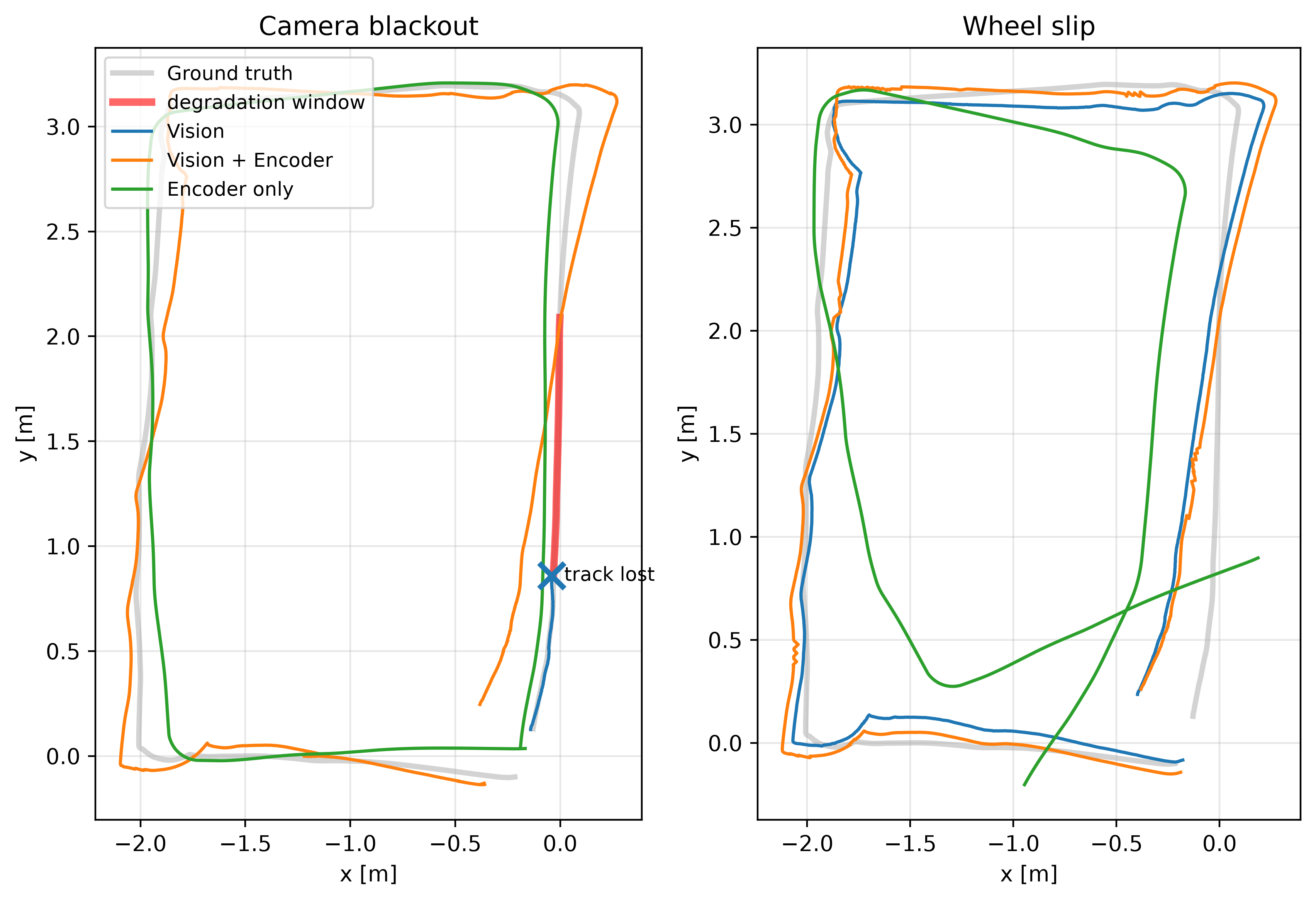}
\caption{Top-down XY trajectories under camera blackout (left) and wheel slip (right) for the SquareCCW2 segment. Ground truth is shown in grey; the three estimator configurations trace the trajectory during and after the degradation. Under blackout the 5\,s degradation window is shaded and track loss occurs at the marked point; under wheel slip, transient bursts (rate 0.3\,Hz, duration 0.1--1.0\,s) are scattered across the whole sequence rather than confined to one window, so no single window is shaded. Vision + Encoder falls back to encoder-only under blackout and recovers bounded error; under slip, the deviation gate keeps Vision + Encoder far closer to Stereo's error than to Encoder only's much larger drift.}
\label{fig:deg-traj-body}
\end{figure}

\subsection{Robustness under Induced Degradation}
\label{sec:degradation}

Two degradations are injected into the dataset before running the estimator to evaluate robustness under single-channel failures. Camera blackout replaces all camera frames with black images over a 5\,s window starting 5\,s into each sequence, simulating transient visual tracking failure from textureless environments, wide-open warehouse spaces with distant roofs, or dynamic objects occluding the scene. Wheel slip injects a Poisson process of brief (0.1--1.0\,s), independent traction-loss bursts across the entire sequence (mean rate 0.3\,Hz).

\begin{table}
\centering
\caption{Mean APE (meters) over the ADI-AMR segments affected by each degradation: camera blackout (all cameras) and wheel slip (scattered transient bursts, rate 0.3\,Hz, duration 0.1--1.0\,s, severity 0.3--0.8, mostly single-wheel). Clean row is the baseline. Lower is better. Best per row in bold.}
\label{tab:degradation}
\begin{tabular*}{\columnwidth}{@{\extracolsep{\fill}}lccc@{}}
\toprule
\textbf{Condition} & \textbf{Stereo} & \textbf{Encoder} & \textbf{Vision +} \\
 & & \textbf{only} & \textbf{Encoder} \\
\midrule
Clean & \adiAmrStereoMean & \adiAmrWheelOnlyMean & \textbf{\adiAmrFusedDiffMean} \\
Camera blackout & \degBlackoutVision & \textbf{\degBlackoutEncoder} & \degBlackoutFused \\
Wheel slip & \textbf{\degSlipVision} & \degSlipEncoder & \degSlipFused \\
\bottomrule
\end{tabular*}

\end{table}

Under camera blackout, the Stereo configuration loses tracking during the 5\,s window and its trajectory error grows without bound. Vision + Encoder falls back onto its encoder-only factor via the state machine described in Section~\ref{sec:state-machine}, immediately disabling the vision branch of the solver and relying on preintegrated wheel odometry alone. Table~\ref{tab:degradation} reports this fallback maintains bounded error at \degBlackoutFused\,m despite the complete absence of visual information. Encoder only is unaffected by blackout by construction, remaining at \degBlackoutEncoder\,m, as the same table shows. This outcome is shown in Fig.~\ref{fig:deg-traj-body} (left panel) for the SquareCCW2 segment; the 5\,s degradation window is highlighted and the point of vision-only track loss is marked on the trajectory. In every evaluated segment, Stereo loses tracking during the blackout window, demonstrating that stereo-only operation is unsuitable for autonomous platforms where transient visual loss is plausible.

Under wheel slip, Stereo remains unaffected at \degSlipVision\,m by construction; the slip affects only reported wheel ticks, not images. Encoder only degrades sharply to \degSlipEncoder\,m, as the accumulated bursts of corrupted wheel displacement inflate trajectory error. Vision + Encoder suppresses most of this degradation, reaching \degSlipFused\,m: the deviation gate described in Section~\ref{sec:state-machine} evaluates the wheel residual against an independent, vision-only reference pose rather than against the fused estimate's own wheel-seeded initial guess, so it detects a genuine wheel-vs-vision disagreement and down-weights the encoder factor's translational rows once the disagreement exceeds its adaptive baseline. Fusion trails Stereo slightly under slip, since Stereo is entirely unaffected while fusion retains some residual influence from a partially-trusted wheel factor.

Under degradation, fusion matches the robustness of whichever single sensor stays unaffected under blackout, falling back to encoder-only via the state machine, and substantially suppresses the other sensor's failure under slip via the deviation gate, without requiring a priori knowledge of which channel will fail. Encoder-only alone shares the bounded-error property under blackout by construction but has no equivalent protection under slip, where it degrades the most of any configuration. This is the operational case for tight sensor coupling: a single configuration that matches the accuracy of the individual sensors on ordinary trajectories, never exhibits the unbounded divergence stereo-only shows under blackout, and never inherits the full magnitude of encoder-only's degradation under slip.

\subsection{Computational Cost}
Table~\ref{tab:runtime} reports the per-frame cost of the estimator on nuScenes, where the joint solve engages throughout all sequences; image fetch and decode are excluded as properties of the dataset export rather than the algorithm, to fairly reflect a live system. Tracking rises from \trackVisionNusc\,ms to \trackFusedNusc\,ms per frame. This increase is not attributable to the encoder residual alone, which adds only a handful of rows to a solve already carrying hundreds of reprojection rows; the fused path also computes an independent visual-only PnP estimate to keep the wheel-slip gate's reference free of wheel-motion bias, and this extra solve accounts for most of the added cost. The Vision+Encoder pipeline runs at \rateFusedNusc\,Hz, more than an order of magnitude beyond a typical camera system (30\,Hz), so the overhead does not affect real-time feasibility.

\begin{table}[t]
\centering
\caption{Per-frame cost of the estimator, where the joint solve engages throughout so the two rows differ only in encoder factor inclusion.}
\label{tab:runtime}
\begin{tabular*}{\columnwidth}{@{\extracolsep{\fill}}lccc@{}}
\toprule
\textbf{Configuration} & \textbf{Track} & \textbf{Rate} & \textbf{Encoder} \\
 & \textbf{(ms)} & \textbf{(Hz)} & \textbf{overhead} \\
\midrule
Vision (nuScenes) & 1.40\,$\pm$\,0.007 & 716 & -- \\
Vision+Encoder (nuScenes) & 1.81\,$\pm$\,0.006 & 551 & +29.8\% \\
\bottomrule
\end{tabular*}

\end{table}

\section{Conclusion}
\label{sec:conclusion}

This work integrates encoder odometry into cuVSLAM as a tightly coupled factor within the existing PnP and bundle-adjustment solve, supporting both differential-drive and Ackermann kinematic models through a unified SE(2) piecewise-arc preintegration formulation with motion-scaled information matrices and a recovery state machine. Evaluation on ADI-AMR over 13 maneuver segments and nuScenes across 9 scenes demonstrates that vision and encoder fusion reduces mean absolute pose error from \adiAmrStereoMean{} to \adiAmrFusedDiffMean{} on ADI-AMR and from \nuscVisionOracle{} to \nuscFused{} on nuScenes. Tracking cost remains sub-2 milliseconds per frame on both platforms. The encoder channel provides the dominant local motion constraint on both platforms, yet its observability is limited to planar vehicle motion and its measurements are corrupted by slip and skid. Visual landmarks provide the complementary global geometric information that a wheel-only estimator lacks, bounding accumulated dead-reckoning error and enabling relocalisation. The fused estimator consequently preserves visual-channel accuracy under nominal conditions, retains bounded error during camera blackout, and limits the propagation of wheel-odometry errors during injected slip.

Future work includes adding IMU as an additional redundant sensing modality, particularly to constrain rotation where encoder odometry is weakest, and online calibration of encoder parameters (wheel radius, baseline) to correct the drift that currently degrades fusion on a subset of segments.

\section*{Acknowledgment}
This work builds on cuVSLAM~\cite{korovko_cuvslam_2025}. We thank the cuVSLAM team,
whose CUDA-accelerated pose solver and bundle-adjustment backend this encoder factor
integrates into directly, and without which this work would have had no host estimator
to build on.

\bibliographystyle{IEEEtran}
\bibliography{VisionEncoderPipeline}

\end{document}